%% file: acl_latex.tex
\documentclass[11pt]{article}
\usepackage[preprint]{acl}
\usepackage{times}
\usepackage{latexsym}
\usepackage[T1]{fontenc}
\usepackage[utf8]{inputenc}
\usepackage{microtype}
\usepackage{amsmath,amssymb,booktabs,graphicx}
\usepackage{pgfplots}
\pgfplotsset{compat=1.18}
\hypersetup{
  pdftitle={Transport KL: Sampler-Side Regularization for Off-Policy Language Model Reinforcement Learning},
  pdfauthor={Ximeng Meng,Han Yang,Tianpei Yang},
  bookmarksnumbered=true
}
\newcommand{\KL}{D_{\mathrm{KL}}}
\newcommand{\E}{\mathbb{E}}
\newcommand{\Var}{\operatorname{Var}}

\newcommand{\sm}{\operatorname{softmax}}
\newcommand{\sg}{\operatorname{sg}}
\newcommand{\hhat}{\widehat h}
\newcommand{\qhat}{\widehat q}
\newcommand{\zhat}{\widehat z}
\newcommand{\passone}{\mbox{pass@1}}
\newcommand{\passfour}{\mbox{pass@4}}

\newcommand{\figureasset}[3]{%
  \IfFileExists{#1}{\includegraphics[width=\linewidth]{#1}}{%
    \begingroup\setlength{\fboxsep}{8pt}\setlength{\fboxrule}{0.35pt}%
    \fbox{\begin{minipage}[c][#2][c]{\dimexpr\linewidth-2\fboxsep-2\fboxrule\relax}
      \centering\small #3\end{minipage}}\endgroup}}

\title{Transport KL: Sampler-Side Regularization for Off-Policy Language Model Reinforcement Learning}
\author{
  Ximeng Meng\thanks{These authors contributed equally.} \\
  Tongji University
  \And
  Han Yang\textsuperscript{*} \\
  Nanjing University
  \And
  Tianpei Yang\thanks{\mbox{Correspondence: \texttt{tianpei.yang@nju.edu.cn}.}} \\
  Nanjing University
}

\begin{document}
\maketitle
\pdfbookmark[1]{Abstract}{paper.abstract}
\begin{abstract}
In asynchronous reinforcement learning (Async RL) for large language models (LLMs), samplers generate rollouts while the trainer updates the model. This overlap reduces delays caused by long responses. However, the off-policy lag introduced by asynchronous execution, together with differences between samplers and trainers even under identical weights, frequently induces training-inference mismatch (TIM), which can lead to training collapse in severe cases. Existing off-policy regularization methods mitigate this issue by penalizing the divergence between trainer policies or between the current trainer and historical samplers, but the model's actual generation behavior is governed by how the sampler responds to updated weights. These trainer-side constraints fail to capture the shift. To address this, we define \textbf{Transport KL}, a sampler-side proximal penalty that constrains the current sampling distribution relative to the historical sampling distribution that generated the data. Specifically, we propose \textbf{Hidden-Calibrated Transport (HCT)} to estimate the current sampling distribution. HCT uses the hidden-state difference between the sampler and trainer at the source weight version. It combines this difference with the trainer's hidden-state shift across weight versions. The estimate is differentiable within the training computation graph, so it can be used to compute the Transport KL penalty. Transport KL serves as a standalone regularizer compatible with other off-policy optimization algorithms. In our experiments, Transport KL outperforms other KL regularization baselines.
\end{abstract}

\input{sections/01-introduction}
\input{sections/02-related-work}
\input{sections/03-preliminaries}
\input{sections/04-methodology}
\input{sections/05-experiments}
\input{sections/06-conclusion}

\phantomsection\addcontentsline{toc}{section}{References}
\bibliography{references}
\clearpage
\appendix
\input{sections/appendix}
\end{document}

%% file: sections/01-introduction.tex
\section{Introduction}
\label{sec:intro}
Reinforcement learning (RL) has become a key paradigm for enhancing the reasoning capabilities of large language models (LLMs) during post-training. On tasks such as mathematical reasoning and code generation, models receive verifiable rewards based on their final answers and refine their generation policies accordingly \citep{o1,r1,deepcoder}. Policy gradient methods leverage this feedback to update token-level probabilities \citep{williams}, such as Proximal Policy Optimization (PPO) and Group Relative Policy Optimization (GRPO) \citep{ppo,grpo}.

As model reasoning capabilities advance, chain-of-thought (CoT) lengths grow substantially, making trajectory generation the primary bottleneck in the training pipeline. In traditional synchronous training, a small number of long trajectories can stall updates for the entire batch, which is known as the long-tail problem. In asynchronous reinforcement learning (Async RL), the trainer updates the model on completed rollouts while samplers continue generating. This overlap reduces long-tail waiting and improves hardware utilization \citep{hybridflow,verl}.

However, Async RL introduces off-policy staleness. Different trajectories within a training batch, or even different subsequences within a single trajectory, may be generated by distinct historical weight versions. Because the trainer continues to update while long responses are still being generated, longer trajectories can accumulate greater version lag \citep{pipelineRL,SAO}. Moreover, even immediately after synchronization with identical weights, the sampler and trainer can assign different next-token probabilities to the same prefix due to differences in compute kernels and numerical precision \citep{vexact,dlc,liu-li-2025-rl-collapse,he2025nondeterminism}. Together, off-policy lag and execution discrepancies between the sampler and trainer frequently cause training-inference mismatch (TIM), which in severe cases triggers training collapse.

To stabilize off-policy updates, prior methods use importance sampling to address policy lag and TIM \citep{fu2026areallargescaleasynchronousreinforcement,yao2025on}, including sequence-level approaches such as GSPO and VESPO \citep{zheng2025groupsequencepolicyoptimization,vespo}, or remove the drift term induced by the mean score under the behavior distribution via score centering \citep{sc}. Another line of regularization adds a KL penalty to the training objective, comparing either the source trainer with the current trainer \citep{production}, or the data-generating source sampler with the current trainer \citep{tml}.

These KL regularization approaches suffer from a fundamental limitation. In Async RL, the policy we ultimately wish to constrain is the one actually executed by the sampler, not the one computed by the trainer \citep{aghajohari2026samplerreplaytrainsampler}. Consequently, a proximal constraint should compare the source sampler that generated the data against the sampler induced by the current weights. After a training update, what directly governs generation is how far the \emph{new sampler} has moved from the sampler that produced the trajectories.

To measure this shift directly, we define \textbf{Transport KL} as the conditional KL divergence from the source sampler to the sampler obtained after publishing the current weights. The practical challenge lies in accessing the second distribution: while the trainer can differentiate through its own logits, the new sampler has typically not yet been run on the recorded prefixes, and its execution cannot be backpropagated through the training graph.

To overcome this, we propose \textbf{Hidden-Calibrated Transport (HCT)}, which constructs a differentiable approximation of the current sampling distribution inside the training computation graph. During generation, the sampler records the input hidden states to the output head; comparing them against replayed source-trainer hidden states captures the training-inference discrepancy at the source version, while comparing current and source trainer hidden states captures the representation shift caused by weight updates. HCT combines these two differences to calibrate the current trainer's logits, yielding an estimate of Transport KL. Furthermore, we observe that HCT can directly reuse the hidden-state records stored for full-vocabulary score centering \citep{sc,fullvocab}, allowing HCT to be seamlessly combined with full-vocabulary score centering for further gains.

Our main contributions are as follows:
\begin{enumerate}
    \item We propose \textbf{Transport KL}, which compares the source sampling distribution that generated the training data against the sampling distribution corresponding to the current weights on the same prefix, defining a proximal penalty directly in terms of sampler-side policy shift across weight versions.
    \item We introduce \textbf{Hidden-Calibrated Transport (HCT)} to approximate the current sampling distribution within the training computation graph and estimate the Transport KL regularizer, stabilizing off-policy LLM RL and improving training performance. We further propose a stop-gradient variant, \textbf{HCT-SG}, which shares the same forward distribution at identical parameters while reducing the backward-pass computation required to estimate Transport KL.
    \item We evaluate both \textbf{distribution prediction and training performance}. By replaying the sampler on held-out prefixes, we verify that HCT predicts the current sampling distribution more accurately than using the current trainer distribution directly. In asynchronous code generation experiments, we compare Transport KL against No KL, Trainer KL, and sampler-to-trainer KL baselines, demonstrating that Transport KL outperforms competing KL regularization baselines.
\end{enumerate}

%% file: sections/02-related-work.tex
\section{Related Work}
\label{sec:related}

\paragraph{Policy Lag and Training-Inference Discrepancy in Async RL.}
In Async RL, off-policy updates reuse responses generated by a behavior policy that can differ from the policy being optimized, as the weights used by the sampler during generation may lag behind the trainer. Executing sampling and training in parallel improves hardware utilization but introduces policy version lag \citep{SAO}. Even with identical weights, the sampler and trainer can produce different next-token distributions on the same prefix due to differences in numerical precision, compute kernels, or batching \citep{verl,vexact,sc}. In Mixture-of-Experts (MoE) models, tiny numerical discrepancies can additionally alter token-to-expert routing \citep{li2026trustregionmaskinglonghorizon,ma2026stabilizingmoereinforcementlearning}. Both sources of discrepancy cause the data-generating behavior policy to diverge from the training policy used to compute gradients.

Several methods have been proposed to stabilize policy updates on off-policy data. By replaying historical trainer weights, prior work compares the sampler and trainer at the same version and tracks trainer shifts across versions \citep{dlc,oldlogits}. SAPO modulates token-level updates with a smooth gating function, whereas GSPO and VESPO construct or adjust sequence-level importance weights \citep{sapo,zheng2025groupsequencepolicyoptimization,vespo}. BPO derives an objective for terminal rewards from policy mirror descent, using a smoothed ratio of complementary probabilities of the selected token under the sampling and current policies \citep{bpo}. Score centering (SC) subtracts the conditional expectation of each token's policy score under the behavior distribution to eliminate the drift term in the expected update \citep{sc}. Sampler Replay uses recorded sampler activations and logits to approximate the sampler's policy gradient  \citep{aghajohari2026samplerreplaytrainsampler}. In our experiments, we adopt full-vocabulary SC because its implementation reconstructs the source sampling distribution from hidden states saved during generation and the corresponding version's output head \citep{fullvocab}, enabling HCT to directly reuse these records.

\paragraph{Proximal Constraints under Training-Inference Mismatch.}
Trust-region methods and KL-penalized PPO control update magnitudes by bounding the divergence between old and new policies \citep{trpo,ppo}. When the sampler and trainer execute separately, the choice of engine used to evaluate the policy distribution alters the meaning of the KL divergence even for the same prefix and weights. Applied Compute computes the KL divergence from the current trainer to the initial trainer of each update round to constrain shifts in the training policy \citep{production}. StableReinforce instead anchors the penalty to the data-generating source sampler, estimating the KL from the source sampler to the current trainer and adding it to the loss \citep{tml}. Trust Region Masking (TRM) likewise monitors divergence between the generating policy and the current training policy, discarding an entire response from gradient computation if any token leaves the trust region \citep{li2026trustregionmaskinglonghorizon}.

In contrast, our work focuses on how much publishing the current weights changes the sampler's next-token distribution on an already-generated prefix. Transport KL therefore compares the source sampling distribution against the sampling distribution induced by the current weights. While the former can be reconstructed from generation records, the current sampler has typically not yet been executed on these prefixes during training. HCT estimates this current sampling distribution by combining the sampler-trainer hidden-state discrepancy at the source version with the trainer's cross-version hidden-state shift, enabling a sampler-side proximal penalty.

%% file: sections/03-preliminaries.tex
\section{Preliminaries}
\label{sec:prelim}

\subsection{Reinforcement Fine-Tuning of LLMs}

Given a prompt $x$, a language model generates a response $y=(y_1,\ldots,y_T)$ token by token. At position $t$, the prefix $c_t=(x,y_{<t})$ defines the current state; the model selects action $a_t=y_t$ according to policy $v_\theta(\cdot\mid c_t)$, and the state transitions to $c_{t+1}=(x,y_{\leq t})$. Upon completion of the response, a verifier assigns a terminal reward $R(x,y)$. The reinforcement learning objective is to maximize the expected reward $J(\theta)=\mathbb E[R(x,y)]$ over prompts $x\sim\mathcal D$ and responses $y\sim v_\theta(\cdot\mid x)$.

Under on-policy sampling, the same policy is used to generate responses and compute gradients. By the autoregressive factorization of response probabilities, the policy gradient of the expected reward is \citep{williams}
\begin{equation}
  \nabla_\theta J(\theta)
  \!=\! \mathbb{E}_{\mathrm{on}}\Bigl[
    R(x,y)\!\sum_{t=1}^{T}\!
    \nabla_\theta\log v_\theta(y_t | c_t)
  \Bigr],
  \label{eq:on-policy-gradient}
\end{equation}
where $\mathbb E_{\rm on}$ denotes the expectation over prompts and on-policy responses. In asynchronous training, the sampler generates responses first and the trainer subsequently computes gradients on the recorded prefixes. Both weight-version lag and execution differences between the two engines can cause the token-generating distribution to deviate from the policy used for gradient computation.

\subsection{Off-Policy Updates and Score Centering}

Fix a generated prefix $c$. Let $q$ denote the behavior distribution actually used by the sampler at $c$, let $v_i=v_\theta(i\mid c)$ be the probability assigned to token $i$ by the current trainer, and let $\psi_i=\nabla_\theta\log v_i$ be the score of token $i$. Let $A$ denote the advantage estimate for the sampled token $a$, treated as a stop-gradient constant during policy updates.

Consider first an unimportance-weighted update $A\psi_a$. If $a$ were drawn from the current policy, probability normalization would ensure $\sum_i v_i\psi_i=0$. Because sampling actually uses $q$, the conditional mean score $m_q(c)=\sum_i q_i\psi_i$ can be nonzero. Taking the expectation over the sampled action and subsequent generation conditioned on prefix $c$ yields
\begin{equation}
  \begin{aligned}
    \mathbb E_q[A\psi_a\mid c]
      ={}& \operatorname{Cov}_q(A,\psi_a\mid c)\\
         &+ \mathbb E_q[A\mid c]\,m_q(c).
  \end{aligned}
  \label{eq:sc}
\end{equation}
Score centering (SC) replaces $\psi_a$ with $\psi_a-m_q(c)$, thereby eliminating the drift term in Eq.~\eqref{eq:sc} \citep{sc}.

Note that for a fixed behavior distribution $q$, $m_q(c)=-\nabla_\theta D_{\mathrm{KL}}(q\Vert v_\theta)$. In an unimportance-weighted update, SC subtracts $A\,m_q(c)$ from $A\psi_a$, so the magnitude and sign of the correction vary with the advantage $A$. Thus, in unimportance-weighted updates, both the SC correction and the gradient of the KL divergence from the source sampler to the current trainer involve the same mean score. Prior work incorporates this KL penalty with a nonnegative coefficient as a regularizer \citep{tml}. All training runs in this paper employ full-vocabulary SC \citep{fullvocab}; the centered expression with effective importance weights is detailed in Appendix~\ref{app:actor}.

\subsection{Sampler and Trainer Distributions on the Same Prefix}

Because generating a single response can span multiple weight publications, we record the source version $j_t$ at each token position. Fixing prefix $c_t$, let $\theta_{j_t}$ denote the weights used when generating token $y_t$, and let $\theta$ denote the current weights. At the source version, $q$ is the actual sampling distribution used during generation, and $u$ is the distribution produced by replaying the same prefix on the trainer with weights $\theta_{j_t}$. At the current version, the trainer produces $v_\theta$, while the sampler under a specified execution protocol $\mathcal E$ produces $s_\theta$. Here, the execution protocol $\mathcal E$ specifies decoding rules, numerical precision, batching strategy, and prefix-cache construction. In controlled replay, the source and current versions share the same protocol, each rebuilding its prefix cache under its own weights.

We focus on the Transport KL $D_{\mathrm{KL}}(q\Vert s_\theta)$ from the source sampling distribution $q$ to the current sampling distribution $s_\theta$ on the same prefix, which measures how the sampling distribution shifts with weight updates. For the source distribution $q$, the trajectory directly logs the log-probability of the sampled token; we reconstruct the full distribution using the hidden states saved during generation and the output head of the corresponding version, denoting the reconstructed estimate by $b$. For the current sampling distribution $s_\theta$, the current sampler has typically not yet been run on that prefix during training; we estimate it via HCT introduced in the next section.

%% file: sections/04-methodology.tex
\section{Methodology}
\label{sec:method}
\begin{figure*}[t]
\centering
\includegraphics[width=\textwidth]{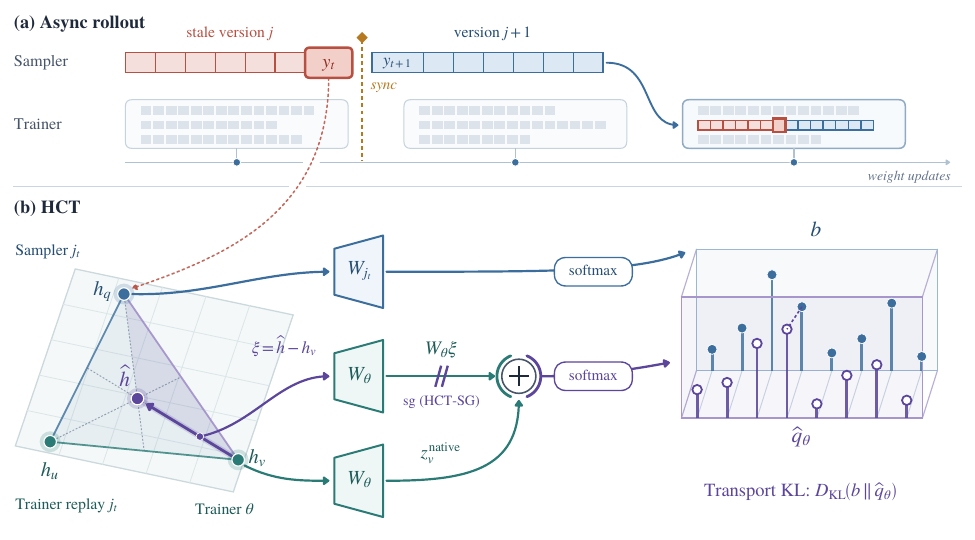}
\caption{\textbf{Estimating Transport KL with HCT on mixed-version rollout trajectories.} In Async RL, adjacent tokens in the same response may be generated by different weight versions. Let token $y_t$ be generated by version $j_t=j$. Fixing prefix $c_t$, the behavior distribution $b$ is reconstructed from the frozen output head of version $j_t$ and the sampler hidden state $h_q$. Source-version trainer replay and the current trainer yield $h_u$ and $h_v$, respectively. Equal HCT calibrates the native logits using the displacement $\xi$ from $h_v$ to the centroid of the three hidden states, approximating the ideal sampler-to-sampler penalty $\KL(q\Vert s_\theta)$ with $\KL(b\Vert\qhat_\theta)$. HCT-SG freezes the entire projected correction $W_\theta\xi$ during backpropagation.}
\label{fig:method}
\end{figure*}

As illustrated in Figure~\ref{fig:method}, Transport KL is realized via HCT to construct a sampler-side proximal regularizer on asynchronously generated trajectories. At each generated token position $y_t$, we reconstruct the source sampling distribution for that prefix using the recorded sampler hidden state and the output head of its corresponding weight version. Next, Hidden-Calibrated Transport (HCT) combines the sampler-trainer hidden-state discrepancy at the source version with the trainer's hidden-state shift from the source version to the current version to estimate the current sampling distribution on the same prefix. Finally, we compute the KL divergence from the source sampling distribution to this estimated distribution and add its average over all valid tokens in the batch to the training loss.

\subsection{Sampler-Side Proximal Penalty}
Let $\mathcal B$ denote the set of all valid response token positions in an update batch. For each position $n\in\mathcal B$, fixing its prefix and recorded source weight version, let $q_n$ be the sampling distribution used when generating that token, and let $s_{\theta,n}$ be the distribution produced by the sampler on the same prefix after loading the current weights $\theta$. Under matched generation and evaluation execution protocols, our target penalty is
\begin{equation}
 R_{\rm sam}(\theta)=
 \frac{1}{|\mathcal B|}\sum_{n\in\mathcal B}
       \KL(q_n\Vert s_{\theta,n}).
 \label{eq:ideal}
\end{equation}
The outer average fixes the prefixes visited during sampling, while the inner expectation ranges over all valid next tokens, including candidate tokens not selected in that rollout. Eq.~\eqref{eq:ideal} averages across tokens and accommodates mixed source versions across recorded positions.

While the first endpoint can be reconstructed, the second endpoint lies outside the training computation graph. We estimate it via HCT. Letting $\qhat_{\theta,n}$ denote the estimated distribution for the second endpoint and $\beta\ge 0$ a scalar coefficient, the training objective is
\begin{align}
 R_{\rm HCT}(\theta)
   &=\frac{1}{|\mathcal B|}\sum_{n\in\mathcal B}
       \KL(\sg(b_n)\Vert\qhat_{\theta,n}),\label{eq:train-kl}\\
 L(\theta)&=L_{\rm base}(\theta)+\beta R_{\rm HCT}(\theta),
 \label{eq:loss}
\end{align}
where $\sg$ denotes the stop-gradient operator and $L_{\rm base}$ is the base policy loss.

\subsection{Transporting Hidden-State Corrections}
For a fixed prefix, let $h_q,h_u,h_v$ denote the input hidden states to the language model output head from the source sampler, source-version trainer, and current trainer, respectively, and let $h_*$ denote the unobserved hidden state of the current sampler. Before deployment, two difference vectors are available: $x_h=h_q-h_u$ measures the execution discrepancy under the source weights, and $d_h=h_v-h_u$ measures the trainer's representation shift since sampling.

HCT uses both the sampler--trainer hidden-state difference $x_h$ at the source version and the trainer's cross-version shift $d_h$ to estimate the hidden-state gap $h_*-h_v$ between the current sampler and current trainer. Given frozen scalar coefficients $\alpha,\gamma$, the current output head matrix $W_\theta$, and the trainer's native logits $z$, we define
\begin{align}
 \xi &= \alpha(h_q-h_u)+\gamma(h_v-h_u),\label{eq:xi}\\
 k_\theta &= W_\theta\xi,\qquad
 \qhat_\theta=\sm_S(z+k_\theta).
 \label{eq:hct}
\end{align}
The subscript $S$ denotes normalization over the sampler's valid vocabulary. Both source-side hidden states are frozen. We preserve the native logits $z$ from the current forward pass and apply $W_\theta$ to the correction vector $\xi$, so that any numerical difference between the native forward pass and an explicit matrix multiplication remains intact in $z$.

In calibration replay, we additionally run the current sampler to obtain $h_*$ and estimate the two coefficients in Eq.~\eqref{eq:xi} via least squares targeting $h_*-h_v$. Adding $\xi$ back to $h_v$ yields a weighted combination of the three known hidden states. Motivated by this, we examine a calibration-free choice that simply averages the three states equally. Setting $\alpha=1/3$ and $\gamma=-2/3$ gives
\begin{equation}
 \hhat=h_v+\xi=\tfrac13(h_q+h_u+h_v).
 \label{eq:thirds}
\end{equation}
We refer to this configuration as \emph{Equal HCT}. When $z=W_\theta h_v$, the predicted logits in Eq.~\eqref{eq:hct} equal $W_\theta\hhat$.

Freezing the fitted coefficients, we compare Fitted HCT against Equal HCT on held-out prefixes. Relative to using the current trainer distribution directly, Equal HCT retains most of the predictive gain of Fitted HCT (Section~\ref{sec:replay-prediction}). Because optimal fitted coefficients may shift with changes in model architecture, data, hardware configuration, or training stage, and recalibrating during training requires extra sampler replays, we adopt Equal HCT in our training experiments. Appendix~\ref{app:calibration} provides the fitting details and analyzes the assumptions under which equal averaging is the minimum mean-squared error linear predictor.

\subsection{HCT-SG}
Full HCT differentiates through both terms summed in Eq.~\eqref{eq:hct}. By contrast, HCT-SG computes $\sm_S(z+\sg(k_\theta))$, recomputing the correction on every forward pass while blocking its gradient. Defining the probability residual $r=\qhat_\theta-b$, and letting $J_z$ and $J_k$ denote the Jacobians with respect to $\theta$ of the native logits and correction logits over $S$, the gradients of the two rules (prior to scaling by $\beta$) at the same parameters are
\begin{align}
 g_{\rm HCT}&=(J_z+J_k)^\top r,&
 g_{\rm SG}&=J_z^\top r .
 \label{eq:backward}
\end{align}
Even with the correction branch stopped, HCT-SG still propagates the calibrated probability residual $\qhat_\theta-b$ into the native logits. Truncating the gradient at $W_\theta\xi$ saves two matrix multiplications in the backward pass by avoiding backpropagation of the correction projection into the hidden states and output-head weights.

\subsection{Reconstructing the Behavior Distribution}
For each generated token position, the sampler stores the input hidden state to the output head along with its corresponding weight version. The trainer reconstructs the source sampling distribution $b$ over $S$ using the frozen output head of that version. Because these reconstructed full-vocabulary probabilities serve both as the target distribution for HCT and for computing full-vocabulary SC expectations, we combine HCT with full-vocabulary SC in our experiments. We also replay the source trainer to recover $h_u$ and project $\xi$ through the current output head (Figure~\ref{fig:method}). In practice, to reduce memory footprint we process positions in chunks, and to save computation we reuse frozen source-side projections within the same update.

Through distribution reconstruction, each token in the rollout buffer only needs to store a vector of the hidden dimension rather than full-vocabulary logits, which would otherwise incur substantial memory overhead.

%% file: sections/05-experiments.tex
\section{Experiments}
\label{sec:exp}

\subsection{Asynchronous Code Generation}
We perform asynchronous reinforcement fine-tuning of Qwen3-4B (with thinking mode enabled) on the TACO subset of DeepCoder Preview \citep{deepcoder,qwen3}. Generated code receives a reward of $1$ if it passes all test cases for a problem and $0$ otherwise. We evaluate on 279 problems from LiveCodeBench, sampling four responses per problem \citep{lcb}. Full protocol details are provided in Appendix~\ref{app:protocol}.

\begin{figure*}[t]
\centering
\includegraphics[width=0.98\textwidth]{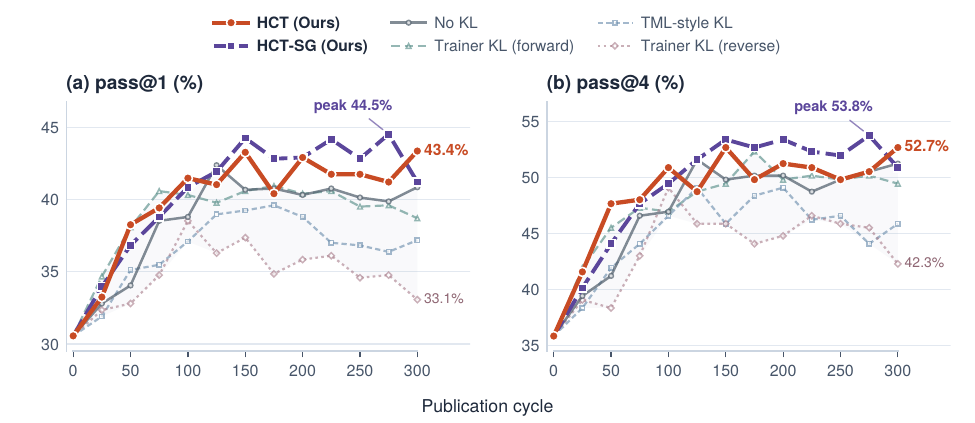}
\caption{Code generation pass rates on LiveCodeBench across six regularization settings. The horizontal axis shows weight publication cycles, each consisting of four policy updates. Each curve corresponds to a single training run, with markers showing measured evaluations at initialization and every 25 cycles thereafter.}
\label{fig:training}
\end{figure*}

All six runs use clipped PPO with full-vocabulary SC. The four baselines are No KL, Trainer KL (forward), Trainer KL (reverse), and TML-style KL from the source sampler to the current trainer \citep{tml}. Both full HCT and HCT-SG compute forward KL from the source sampling distribution to the current sampling distribution predicted by Equal HCT. All regularized runs use $\beta=0.01$.

\begin{table}[t]
\centering
\small
\setlength{\tabcolsep}{3pt}
\begin{tabular}{@{}lccc@{}}
\toprule
Method & KL Endpoints & \passone{} & \passfour{}\\
\midrule
No KL & --- & 40.86 & 51.25\\
Trainer KL (forward) & $u\to v$ & 38.71 & 49.46\\
Trainer KL (reverse) & $v\to u$ & 33.06 & 42.29\\
TML-style KL & $b\to v$ & 37.19 & 45.88\\
\midrule
HCT & $b\to\qhat$ & \textbf{43.37} & \textbf{52.69}\\
HCT-SG & $b\to\qhat$ & 41.22 & 50.90\\
\bottomrule
\end{tabular}
\caption{LiveCodeBench pass rates (\%) at publication cycle 300. $a\to b$ denotes $\KL(a\Vert b)$.}
\label{tab:training}
\end{table}

In Figure~\ref{fig:training}, the highest values for both metrics occur with HCT-SG at publication cycle 275, reaching 44.53\% \passone{} and 53.76\% \passfour{}. At cycle 300, full HCT leads all six runs on both metrics at 43.37\% \passone{} and 52.69\% \passfour{}, outperforming No KL by 2.51 and 1.43 percentage points, respectively (using unrounded scores; Table~\ref{tab:training}). By cycle 300, both HCT variants surpass all other KL baselines on both pass rates. These results favor sampler-side regularization: Transport KL penalizes cross-version shifts in the sampler's distribution that trainer-side regularizers can underestimate.

\subsection{Predicting the Sampling Distribution on Held-Out Prefixes}
\label{sec:replay-prediction}
To compare the prediction error of Equal HCT and Fitted HCT, we select two adjacent weight versions from a separate training run and replay the updated sampler on 64 held-out prompts not used for fitting. Six prefixes are extracted per prompt, and all predictors share the same prefixes and sampler vocabulary. Prediction error is measured as $\KL(s_\theta\Vert p)$ from the true sampling distribution $s_\theta$ to the predicted distribution $p$, averaged first across prefixes within each prompt and then across prompts (Appendix~\ref{app:replay}).

\begin{figure}[htbp]
\centering
\includegraphics[width=\linewidth]{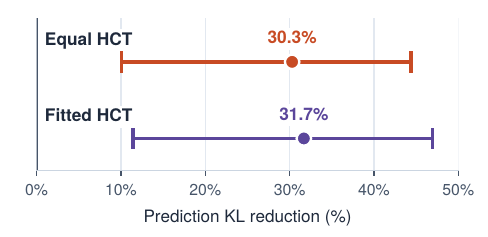}
\caption{Mean prediction KL reduction relative to the current trainer. Points denote estimates over 64 held-out prompts, and horizontal bars denote 95\% confidence intervals from paired prompt-level bootstrap resampling.}
\label{fig:replay}
\end{figure}

Relative to the current trainer distribution $v^S$ normalized over the sampler vocabulary, Equal HCT and Fitted HCT reduce the mean prediction KL by 30.3\% and 31.7\%, respectively (Figure~\ref{fig:replay}). The additional reduction from fitting is 1.4 percentage points, with a paired 95\% confidence interval of $[-7.4,\,8.8]$ percentage points. Because Equal HCT retains most of the predictive gain in this replay, we adopt Equal HCT in our main training runs, avoiding the need to recalibrate for each new run.

We further conduct an ablation on Fitted HCT by holding the trainer-shift coefficient fixed and comparing prediction error with and without the source sampler-trainer hidden-state discrepancy term. Using only the trainer shift reduces the mean prediction KL by 15.5\% relative to the baseline; adding the source sampler-trainer discrepancy term increases the reduction to 31.7\%.

%% file: sections/06-conclusion.tex
\section{Conclusion}
\label{sec:conclusion}
We introduced Transport KL, a sampler-side proximal regularizer for off-policy Async RL in LLMs that constrains how the sampler's next-token distribution shifts after weight updates relative to the source sampling distribution that generated each token. To estimate the current sampling distribution during training, we proposed HCT, along with a stop-gradient variant HCT-SG that produces identical forward predictions at the same parameters while reducing backward-pass computation. In sampler replay on held-out prefixes, HCT predicts the current sampling distribution more accurately than using the current trainer distribution directly; in our training experiments, Transport KL outperforms other KL regularization baselines.

\section*{Limitations}
\phantomsection\addcontentsline{toc}{section}{Limitations}
HCT requires access to the sampler's input hidden states to the output head, the output head matching the generating weight version, and replayed hidden states from the source trainer. Inference APIs that return only sampled token probabilities would require additional instrumentation to expose these states. Although combining HCT with full-vocabulary SC allows reusing part of the hidden-state records, storage overhead still scales with the hidden dimension and the number of tokens buffered in the asynchronous queue.

Transport KL constrains next-token distributions on observed rollout prefixes, whereas its effect on the full response distribution also depends on which prefixes the sampler visits after a weight update. Moreover, when the source sampler and source trainer disagree on a prefix, the Equal HCT surrogate penalty can be nonzero even before weights are updated.

Finally, the suitability of fitted calibration coefficients may vary across execution environments and training stages. Differences in hardware and training configurations can alter the relative throughput of sampling and training, and queue backlog can fluctuate over a single run, shifting the distribution of policy lag received by the trainer. Future work could investigate periodically replaying a small set of prefixes to refresh calibration coefficients and determine when the resulting training gains outweigh the additional replay cost.

%% file: sections/appendix.tex
\section{PPO and Full-Vocabulary Score Centering}
\label{app:actor}
For each valid token, let $a$ denote the sampled action, $A$ the whitened advantage, and $\ell_a^{\rm roll}$ the log-probability recorded during generation. Define the probability ratio for the sampled action as $r_a^{\rm roll}=\exp(\log v_a-\ell_a^{\rm roll})$. For $i\in S$, the probability $b_i$ reconstructed from the frozen source-version output head yields the ratio $r_i^{\rm rec}=v_i/b_i$. In our implementation, log-probability ratios are clamped to $[-20,20]$ before exponentiation.

Given a ratio $r$, let $\bar r$ denote $r$ clipped to $[1-\epsilon,1+\epsilon]$. The token-level clipped PPO loss is $\max(-Ar,-A\bar r)$. When $A<0$, the dual-clip loss takes the minimum of this value and $-cA$, with $\epsilon=0.2$ and $c=3$. Denote this loss by $\ell_{\rm clip}(r,A)$ and the gating function of its active derivative branch by $f(r,A)$. Away from branch boundaries and strictly inside the numerical clamping interval,
\begin{equation}
 f(r,A)=
 \begin{cases}
  {\bf1}\{r<1+\epsilon\}, & A\geq 0,\\
  {\bf1}\{1-\epsilon<r<c\}, & A<0 .
 \end{cases}
 \label{eq:ppogate}
\end{equation}
The implementation also applies the derivative mask corresponding to numerical clamping. Letting $f_i=f(r_i^{\rm rec},A)$, the token-level actor loss can be written locally as
\begin{align}
 L_a={}&\ell_{\rm clip}(r_a^{\rm roll},A)\nonumber\\[-2pt]
       &+A\sum_{i\in S}\sg(v_i f_i)\log v_i .
 \label{eq:actor}
\end{align}
The factor $v_i$ arises from the identity $b_i r_i^{\rm rec}=v_i$ on the active branch. The retained probability mass is summed directly without renormalization. Even if the sampled action triggers clipping and its PPO derivative vanishes, other vocabulary candidates still contribute to the centering term. Under full support, exact behavior ratios, and no clipping, the mean importance-weighted score is $\sum_i v_i\nabla\log v_i=0$. When summation is restricted to $S\subset V$, it instead equals $\nabla v(S)$.

\section{Calibration and Hidden-State Model}
\label{app:calibration}
\paragraph{Fitted Correction.}
For replay data where the current sampler hidden state $h_*$ is observed, define $y_h=h_*-h_v$. Given the two predictor vectors $x_h$ and $d_h$ from Section~\ref{sec:method}, we fit two scalar coefficients without an intercept by minimizing $\E_{\rm fit}\|y_h-\alpha x_h-\gamma d_h\|_2^2$. Fitting uses 288 hidden-state observations from 24 prompts across two checkpoints. For our Qwen3-4B calibration data and execution setup, the fit yields $\alpha = 0.451714$ and $\gamma = -0.608434$. The fitted coefficients are then frozen and evaluated on held-out prefixes from a separate training trajectory (Appendix~\ref{app:replay}).

\paragraph{Equal Averaging Reduces Hidden-State Prediction Error.}
Consider a scalar projection of the hidden state. Let $\mu_0$ and $\mu_1=\mu_0+\delta$ denote the latent values at the source and current versions, respectively:
\begin{align*}
 h_q=\mu_0+\eta_0,\quad & h_u=\mu_0+\varepsilon_0,\\
 h_*=\mu_1+\eta_1,\quad & h_v=\mu_1+\varepsilon_1 .
\end{align*}
Assume the four execution noise terms are mutually independent with zero mean and common variance $\sigma^2>0$, and that the shift $\delta$ has zero mean, variance $\tau^2$, and is independent of all execution noise terms. Expectations are taken over prefixes, weight-version pairs, and repeated executions. Letting $X=(h_q-h_u,h_v-h_u)^\top$ and $Y=h_*-h_v$, the normal equations are
\begin{align*}
 \E[XX^\top]&=
 \begin{pmatrix}2\sigma^2&\sigma^2\\
                 \sigma^2&2\sigma^2+\tau^2\end{pmatrix},\\
 \E[XY]&=(0,-\sigma^2)^\top .
\end{align*}
Solving yields $\alpha^*=\sigma^2/(3\sigma^2+2\tau^2)$ and $\gamma^*=-2\alpha^*$. Thus, each of the two source observations receives weight $\alpha^*$ while the current observation receives weight $1-2\alpha^*$. When $\tau^2=0$, all three weights are equal. The prediction error of the fixed equal-weight estimator is
\[
 (\eta_0+\varepsilon_0+\varepsilon_1)/3-\eta_1-2\delta/3 ,
\]
which has mean-squared error $4\sigma^2/3+4\tau^2/9$, compared with $2\sigma^2$ when using only the current trainer. Under this model, equal averaging improves hidden-state prediction whenever $\tau^2<3\sigma^2/2$.

\paragraph{From Hidden-State Error to Prediction KL.}
Let $z_*$ be the true sampler logits, $s=s_\theta$ the corresponding distribution, and $\Delta z=\zhat-z_*$ the logit prediction error over $S$. From the two softmax normalizing constants, we have the exact identity
\begin{equation}
 \KL(s\Vert\qhat)=\log\E_s[e^{\Delta z}]-\E_s[\Delta z].
 \label{eq:predictkl}
\end{equation}
For small errors, the leading term is $\Var_{s_\theta}(\Delta z)/2$. When both endpoints share the same linear output head, the local quadratic form in hidden-state error is given by $W_\theta^\top F_{s_\theta}W_\theta$, where $F_p=\operatorname{diag}(p)-pp^\top$. Least-squares fitting weights squared errors equally across hidden-state coordinates, whereas prediction KL depends on how errors affect token probabilities after projection through the output head. Accordingly, Section~\ref{sec:replay-prediction} directly compares prediction KL on held-out prefixes.

\section{Predicted Distributions, Local Gradients, and Vocabulary Support}
\label{app:geometry}
\paragraph{Prediction Error vs.\ Gradient Error.}
Fix a prefix and source distribution $q$. In a locally differentiable model of the sampler, let $J_*$ and $\widehat J$ denote the Jacobians of the current sampler logits and surrogate logits with respect to parameters $\theta$. When both KL divergences share the left endpoint $q$, the surrogate penalty gradient minus the true penalty gradient equals
\[
 (\widehat J-J_*)^\top(s_\theta-q)
 +\widehat J^\top(\qhat-s_\theta).
\]
The replay in Section~\ref{sec:replay-prediction} measures the distributional discrepancy between $\qhat$ and $s_\theta$.

\paragraph{Vocabulary Support.}
Suppose the source distribution $q$ has support $S$, while the trainer distribution $v$ is normalized over the full output vocabulary $V$. Letting $v(S)=\sum_{i\in S}v_i$ and $v_i^S=v_i/v(S)$ for $i\in S$, we have
\[
 \KL(q\Vert v)=\KL(q\Vert v^S)-\log v(S).
\]
Whenever the trainer places probability mass outside $S$, using the raw distribution $v$ incurs an extra penalty $-\log v(S)$. So that prediction KL reflects only probability differences over valid tokens, controlled replay normalizes all predicted distributions over $S$. If KL is estimated from sampled actions with $a\sim q$ and $r=v_a/q_a$, then $\E_q[r]=v(S)$, and hence $\E_q[r-1-\log r]=\KL(q\Vert v)+v(S)-1$. Our training baselines compute KL by summing directly over the vocabulary, while the PPO sampled-action ratio uses the action log-probability recorded during generation (Appendix~\ref{app:actor}).

\section{Experimental Reproducibility Details}
\label{app:protocol}
\subsection{Code Generation}
\paragraph{Data and Scoring.}
We train Qwen3-4B on the TACO subset of DeepCoder Preview \citep{deepcoder_dataset2025} using its thinking-mode chat template. We evaluate the model on LiveCodeBench \texttt{code\_generation\_lite} v5 \citep{livecodebench_dataset}. Table~\ref{tab:dense-config} lists the optimization settings.

The judge extracts the last closed code block appearing after the end-of-thinking marker, or from the full response if the marker is absent. Code passing all tests scores $1$; formatting errors, test failures, timeouts, or container resource failures score $0$. Responses hitting the length limit are scored under the same rule, and samples without a judge verdict are recorded as execution errors. LiveCodeBench evaluates against both public and private tests, with four sampled responses per problem.

\begin{table}[tbp]
\centering
\small
\setlength{\tabcolsep}{3pt}
\begin{tabular}{@{}ll@{}}
\toprule
Setting & Value\\
\midrule
Base random seed & 20261026\\
Actor learning rate & $10^{-6}$\\
Critic learning rate & $10^{-5}$\\
AdamW $\beta$ parameters & $(0.9,0.999)$\\
AdamW $\epsilon$ & $10^{-8}$\\
Weight decay & $0.01$\\
Gradient norm clip & $1$\\
Value loss clip & $0.2$\\
\bottomrule
\end{tabular}
\caption{Shared optimization settings across the six Qwen3-4B code generation runs.}
\label{tab:dense-config}
\end{table}

\paragraph{Sampling and Policy Updates.}
Four A100 GPUs perform fully sharded training, while three additional A100 GPUs each run a vLLM sampler with tensor parallelism of 1. One response is sampled per prompt during training. Both training and evaluation sample over the valid vocabulary at temperature $1$ with a maximum response length of 8,192 tokens; all training prompts fit within the 4,096-token input limit. A separate value network is warmed up for ten minibatches, after which all six runs start from the same policy and value checkpoints.

The judge reward $R$ is placed on the final response token. Generalized Advantage Estimation \citep{gae} uses both discount factor and trace decay equal to $1$, with zero terminal value upon EOS or reaching the length cap. Thus, the raw advantage at position $t$ is $R-V_t$ and the value target is $R$. Each update batch uses 16 responses, whitening advantages across all valid response tokens. Advantage whitening, policy loss, and KL share the same mask, which includes model-generated reasoning tokens. The regularized runs add the KL penalty to the policy loss.

\paragraph{Learning Curves.}
The horizontal axis of Figure~\ref{fig:training} measures weight publication cycles, each spanning four policy updates. Evaluations occur at initialization and every 25 cycles thereafter, plotting measured values from cycle 0 through cycle 300. Each method corresponds to a single training run. Each run independently consumes asynchronously sampled data.

\paragraph{Source Behavior Distribution Reconstruction.}
The Qwen3-4B output head has 151,936 rows, of which the first 151,669 form the sampler's valid vocabulary. Each response token stores the 2,560-dimensional BF16 hidden state after final normalization prior to the output head (5\,KiB). During training, hidden states are retrieved by token position and multiplied by the frozen output head of the corresponding generating version to reconstruct the source distribution. Reconstructed values are verified against logged sampled-action log-probabilities within a tolerance of $10^{-3}$. SC and HCT share this source-side projection. The training kernel preserves native BF16 logits, computes the correction projection in FP32, and normalizes the calibrated logits in FP64.

\subsection{Controlled Sampler Replay}
\label{app:replay}
\paragraph{Prefixes and Execution Protocol.}
Held-out replay uses pre-selected adjacent weight versions. We select 64 distinct prompts from the training rollout archive, each with at most 2,048 input tokens and a response of at least 513 tokens. From each response, we extract positions 0, 1, 8, 32, 128, and 512. The trainer runs in BF16 with FlashAttention-2. The sampler runs in BF16 vLLM eager mode with a single prompt per request, rebuilding the prefix cache, recording the next-token distribution, and then appending the specified token. Offline output-head projections use FP64.

\paragraph{Prediction Error and Confidence Intervals.}
For each candidate distribution $p$, we average $\KL(s_\theta\Vert p)$ over the six positions within each prompt and then over the 64 prompts, denoting the result by $\bar K_p$. Figure~\ref{fig:replay} reports the relative reduction $100(1-\bar K_p/\bar K_{v^S})\%$ against the current trainer $v^S$. The additional reduction of Fitted HCT over Equal HCT is also normalized by $\bar K_{v^S}$ and expressed in percentage points.

We estimate 95\% confidence intervals from the 2.5th and 97.5th percentiles of the reductions over 2,000 paired prompt-level resamples. In a post hoc ablation on the same prefixes, we hold the fitted trainer-shift coefficient fixed and compare prediction error with and without the source-side hidden-state difference term.